\documentclass[11pt,letterpaper]{article}
\usepackage{pampa-techreport}
\usepackage[section]{placeins}
\usepackage{float}   
\newtcolorbox{promptbox}[1]{enhanced,unbreakable,
  colback=gsPanel!45,colframe=gsAccent,boxrule=0.5pt,arc=1.5mm,
  left=4mm,right=4mm,top=4mm,bottom=3mm,
  attach boxed title to top left={xshift=4mm,yshift=-2.2mm},
  boxed title style={colback=gsAccent,colframe=gsAccent,arc=1mm,boxrule=0pt},
  coltitle=white,fonttitle=\sffamily\bfseries\footnotesize,title={#1}}

\title{{\fontsize{11}{14}\selectfont\color{gsMuted}T\,E\,C\,H\,N\,I\,C\,A\,L\quad R\,E\,P\,O\,R\,T}\\[0.1em]
  PAMPA: Photos And Multilingual Polygon Annotations}

\author[1]{Noé Y. Flandre}
\author[1]{Ananthu Aniraj}
\author[2]{Roberto Interdonato}
\author[1]{Hugo Riffaud de Turckheim}
\author[3]{Sara Beery}
\author[4]{Sylvain Lobry}
\author[1]{Diego Marcos}

\affil[1]{EVERGREEN, Inria, Univ.\ Montpellier, France}
\affil[2]{CIRAD, UMR TETIS, Montpellier, France}
\affil[3]{MIT, Cambridge, MA, USA}
\affil[4]{Université Paris Cité, LIPADE, Paris, France}
\date{}

\begin{document}
\maketitle

\begin{abstract}

Vision-language models (VLMs) are gaining traction across many computer vision applications, including remote sensing (RS). However, most existing geocoded text datasets used for RS-VLMs stem from either captions of very high resolution imagery or land cover maps, limiting their vocabulary and geographic coverage. We introduce PAMPA, an open, multilingual release of 118M geolocated texts describing the Earth's surface. Its first component is a corpus of 99.9M sentences in 88 languages tied to 2.60M OpenStreetMap polygons, drawn from websites, Wikipedia and Wikivoyage articles along with mappers' descriptions. All sentences carry two land-use relevance labels from two small language models, chosen on a human-annotated benchmark, together with an English translation when not already in English and an embedding when the sentence is relevant for land use. Its second component describes 8.9M geotagged photos from eight online platforms through 17.8M captions from two vision-language models, along with their embeddings. On a spatially held-out set, text predicts EUNIS habitats and ESA WorldCover classes better than baselines that ignore the text in most settings considered. We also find that sentences labeled as relevant for land use carry more signal than others while translating text barely impacts performance. PAMPA is designed as a training dataset for geospatial VLMs with a broader open vocabulary and geographic coverage than existing datasets.
\end{abstract}

\section{Introduction}

Earth Observation (EO) has unlocked the ability to analyze the surface of our planet at a massive scale. The main drivers of such progress can be attributed to the abundance of satellite images as well as advances in algorithms required to make sense of this imagery. 
However, images of the Earth seen from space can only capture so much of the detail that we see on the ground.
Nowadays it is relatively easy to distinguish a forest from a set of buildings in satellite imagery with computer vision methods. Meanwhile it is much harder to identify forest structure under the canopy, determine how a field is farmed, or to tell if a vineyard is grown under a specific appellation. For instance, we may capture information about the appellation place using satellite images and describe the grape varietals with ground level photographs, but we are likely to miss the appellation's specific rules using imagery alone. This kind of knowledge can instead be found in what people write about a place or in what the ground-level images capture about the land, which can itself be described with great details through text.

Prior works have started to grow interest in pairing remote sensing images with text for Earth Observation. An early example is RSVQA~\citep{rsvqa} which built questions and answers on remote sensing imagery using OpenStreetMap. This also translated into collecting image and caption pairs to train vision language models (e.g. RemoteCLIP~\citep{remoteclip}, RS5M~\citep{rs5m}, SkyScript~\citep{skyscript}, RSTeller~\citep{rsteller}, ChatEarthNet~\citep{chatearthnet} and GAIA~\citep{gaia}). These efforts mostly relied on high-resolution remote sensing imagery since it makes objects easier to interpret for human annotators.
Most of the datasets used to train these VLMs are scraping captions, alt text of images from the web, or generate captions using large language models (LLMs) from OpenStreetMap tags, land cover maps or the remote sensing images themselves. We also note attempts at improving VLMs spatial understanding using other modalities. For instance GroundSet~\citep{groundset} derived annotations from cadastral vector data to close the gap on this matter. Other VLMs add pixel-level grounding (GeoPixel~\citep{geopixel}) while others focus on multispectral (Llama3-MS-CLIP~\citep{msclip}) or temporal imagery (EarthDial~\citep{earthdial}) even though their text still mostly relies on what is visible in the image.

Prior research works also explored text tied to geographic places. 
For example \citet{wikisatnet} paired geolocated Wikipedia articles with satellite images, using weak labels extracted from predefined categories via regular expressions, a process they deemed noisy. Language models now make it possible to filter and harmonize such text. FineWeb-Edu~\citep{fineweb} demonstrated this process at scale to select educational web pages for pretraining corpora. We follow this direction but unlike \citet{wikisatnet} we choose to not map text to predefined categories. To make the most of the information present in open text, we rather choose to keep every collected sentence and assign it a land-use relevance label using large language models. We also go beyond English Wikipedia articles and geolocated points since we include multilingual text sources tied to polygons. Some foundation models such as AlphaEarth Foundations~\citep{alphaearth} also rely on geotagged text as an auxiliary training task, but do not release this data. Ecology has also been tackling such problems with WildSAT~\citep{wildsat} and EcoWikiRS~\citep{ecowikirs} which aligned remote sensing images with Wikipedia text about species and their habitats. As a comparison, our approach focuses on describing the place itself and the land surrounding it. Beyond geotagged text itself, other works aligned locations with images (GeoCLIP~\citep{geoclip} and SatCLIP~\citep{satclip}). 

\begin{figure}[tbp]
  \centering
  \includegraphics[width=0.9\linewidth]{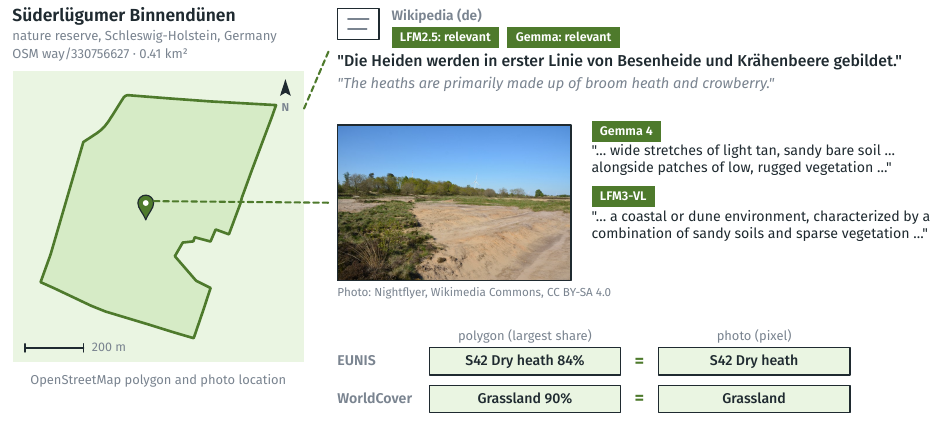}
  \caption{A sample of a place in the PAMPA dataset: the Süderlügumer Binnendünen nature reserve (Germany, 0.41\,km\textsuperscript{2}). A sentence is attached from its German Wikipedia article, tied to its OpenStreetMap polygon. It is labeled relevant for land use by both LFM2.5 and Gemma and comes with an NLLB-200 English translation. A geotagged photo taken inside the polygon carries two captions of which we only show excerpts. These captions are generated by Gemma~4 and LFM3-VL. The EUNIS and WorldCover classes for the polygon and the photo are dry heath and grassland. Photo: Nightflyer, Wikimedia Commons, CC BY-SA 4.0.}
  \label{fig:teaser}
\end{figure}

A complementary means to capture information about the land is to leverage geotagged ground level photos. 
Large collections of such photos exist such as YFCC100M~\citep{yfcc100m}, iNaturalist~\citep{inat2017}, OpenStreetView-5M~\citep{osv5m} as well as camera traps like iWildCam~\citep{iwildcam}. These datasets are often surrogate means to describe the land since they mostly focus on species recognition or visual geolocation and rarely come with textual descriptions. Another line of work also grew interest in binding ground level photos, text and satellite imagery in a shared space (Sat2Cap~\citep{sat2cap}, TaxaBind~\citep{taxabind}, GRAFT~\citep{mall2024remote}, SenCLIP~\citep{senclip} and TimeSenCLIP~\citep{timesenclip}). We build on this interest in ground-level photographs by captioning them at scale to extract descriptions of the land features they hold.

To this day, remote sensing VLMs are therefore trained on text with a limited scope. The vast majority of their training datasets are solely in English, and rely on text mostly coming from image captions, alt text or existing maps. Such approaches under-exploit the semantic diversity text may capture. To our knowledge, the remote sensing community still lacks an open and multilingual corpus of geolocated text at a global scale to train such models. To this end, we introduce PAMPA (Photos And Multilingual Polygon Annotations), an open and multilingual dataset of text describing the Earth's surface and tied to geographic footprints. Figure~\ref{fig:teaser} showcases a sample of PAMPA. Our contributions are the following: 

\begin{itemize}
  \item A multilingual dataset of 118M geolocated texts describing the Earth's surface. A text is either a sentence or a photo caption obtained from two different pipelines:
  \begin{itemize}
    \item \textbf{Text from polygons:} 99.9M sentences covering 88 languages, linked to OpenStreetMap polygons and collected from websites, Wikipedia~\citep{wikipedia} and Wikivoyage~\citep{wikivoyage} articles, as well as mappers' descriptions. Each sentence has two land-use relevance labels from two different small LLMs, an English translation when not already in English, as well as a textual embedding when flagged relevant for land use. The sentences span all continents, with 57\% in Europe, 21\% in North America, 14\% in Asia, 3\% in South America, 2\% in Oceania and 2\% in Africa.
    \item \textbf{Text from photos:} 17.8M machine generated captions, with their text embeddings, two for each of 8.9M geotagged photos from eight online platforms. The photos span all continents, with 32\% in Europe, 27\% in North America, 16\% in Asia, 9\% in Africa, 9\% in South America and 6\% in Oceania.\end{itemize}
  \item An assessment of the dataset against EUNIS habitats~\citep{eunis_map} and ESA WorldCover~\citep{worldcover} on spatially held-out regions using both a language model and a nearest neighbors classifier as predictors.
\end{itemize}

We designed PAMPA as an open training dataset for geospatial VLMs in the hope of giving these models a broader knowledge about places that pixels miss. We do not train such a model in this release and leave this endeavor for future work. We open source this dataset as a preliminary version. This is an ongoing project which comes with its own limitations discussed in further depth in Section~\ref{sec:limitations}. We outline the licenses associated with the data at the end of the report, in \hyperref[sec:data]{Data and code availability}. The remainder of this report is organized as follows: we first describe how we built the internet text corpus, its collection, labeling and translation, before explaining our pipeline for captioning geotagged photos in a following section. We conclude this report with an assessment of our data on EUNIS and WorldCover, a discussion of the limitations and a final conclusion.

\section{Text from polygons}

\begin{figure}[tbp]
  \centering
  \includegraphics[width=\linewidth]{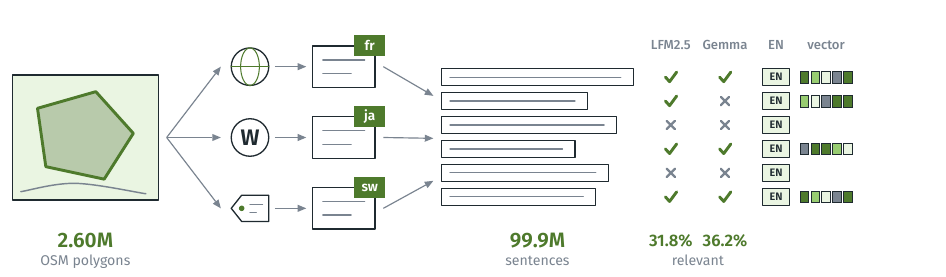}
  \caption{Overview of the multilingual internet corpus pipeline. For each OpenStreetMap polygon we collect text from associated websites, Wikipedia and Wikivoyage articles, and mappers' descriptions. We flag each text with its language and we split it into sentences. For every sentence we provide a land use relevance label from two language models (LFM2.5 and Gemma). We give each sentence an English translation if not already in English and if it is flagged relevant for land use, we provide an embedding (i.e. a vector).}
  \label{fig:corpus-pipeline}
\end{figure}

The first component of PAMPA is a multilingual geotagged corpus relying on internet sources. The text is segmented at the sentence level and each sentence is tied to an OpenStreetMap polygon. We refer to this component as the corpus in the rest of the report. Its pipeline is illustrated in Figure~\ref{fig:corpus-pipeline}.

\subsection{Sources and collection}

\begin{figure}[tbp]
  \centering
  \includegraphics[width=\linewidth]{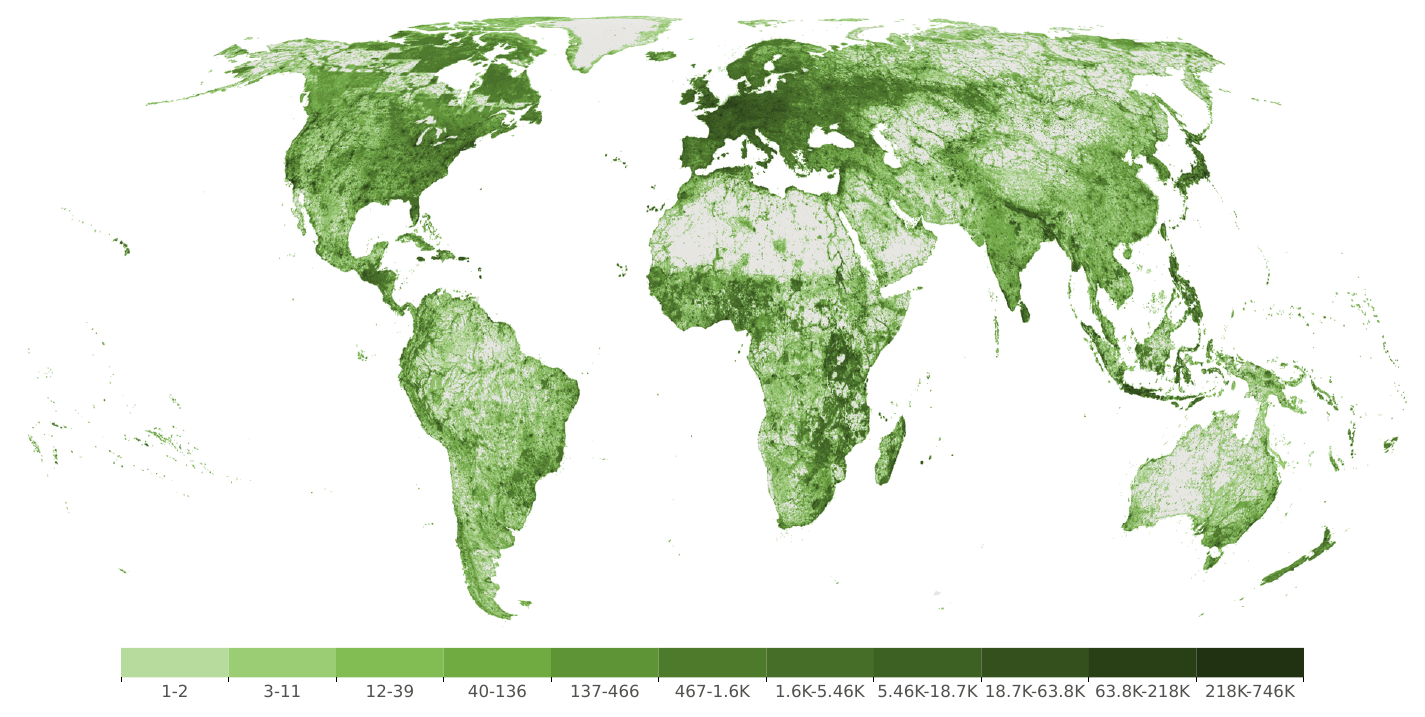}
  \caption{Geographic distribution of the 846M distinct OpenStreetMap
  polygons in the 386
  Geofabrik extracts (OSM data of 25 June--25 July 2026), counted per H3
  cell at resolution 5. Objects shared by several extracts are counted once.}
  \label{fig:pbf-map}
\end{figure}

 In order to collect geolocated text, we first and foremost needed to find geographic footprints. We decided to use OpenStreetMap (OSM)~\citep{osm} polygons as the geographic unit to link our textual descriptions to. For ease of data handling, we decided to download PBF extracts from Geofabrik~\citep{geofabrik} instead of relying on APIs (e.g. the Overpass API~\citep{overpass}) which would hit limits at scale. These PBF extracts are served as multiple worldwide regions, each zone containing the OpenStreetMap polygons geographically tied to it. This first stage led to downloading 386 .osm.pbf extracts, covering about 846 million OSM polygons for a size of 83 GB. These extracts are dated from 25 June to 25 July 2026. Figure~\ref{fig:pbf-map} outlines the spatial distribution of the OSM polygons fetched.

Once OpenStreetMap objects were fetched, we decided to only keep objects defined as areas since we focus on describing the land. Non area objects would include traffic signs, bus stops or drinking fountains which seemed less relevant for our study. This choice translated into keeping solely closed ways (i.e. first node equals last and not tagged as \texttt{area=no}) and relations (i.e. \texttt{type=multipolygon} or \texttt{type=boundary}). Text-wise, we filtered these OSM polygons in order to keep solely geometries having tags we could derive text from.  This resulted in keeping three main text sources:

\begin{itemize}
    \item Miscellaneous websites reachable via the tags \texttt{website} and \texttt{contact:website}
    \item Wikipedia~\citep{wikipedia} and Wikivoyage~\citep{wikivoyage} articles with the tags \texttt{wikidata}~\citep{wikidata} and \texttt{wikipedia}
    \item Mappers' descriptions via the \texttt{description} and \texttt{description:<suffix>} tags
\end{itemize}

\begin{figure}[tbp]
  \centering
  \includegraphics[width=0.85\linewidth]{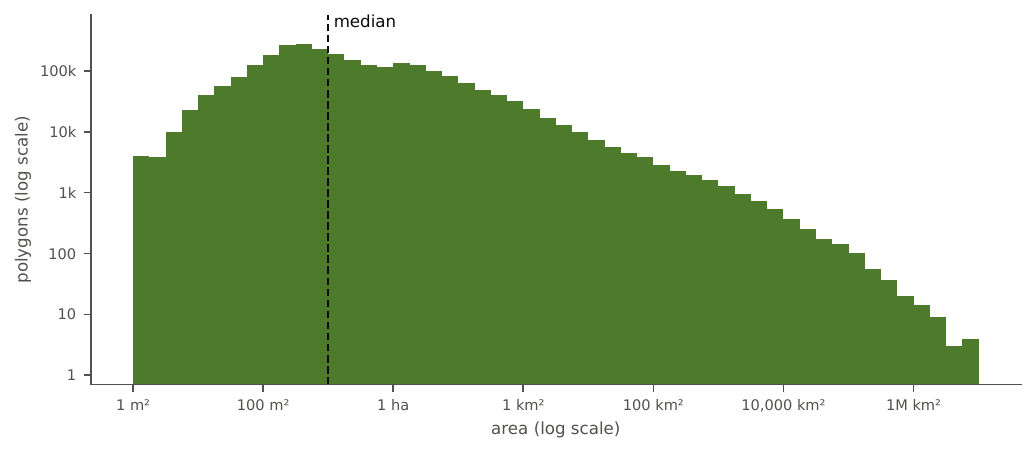}
  \caption{Distribution of polygon areas in the corpus (log scale). These are polygons with text only.}
  \label{fig:polygon_areas}
\end{figure}

This filtering on geometries and tags resulted in 3.50M polygons out of which 2.60M with associated text. Figure~\ref{fig:polygon_areas} plots the area distribution of the polygons with text we kept.

\begin{figure}[tbp]
  \centering
  \includegraphics[width=0.85\linewidth]{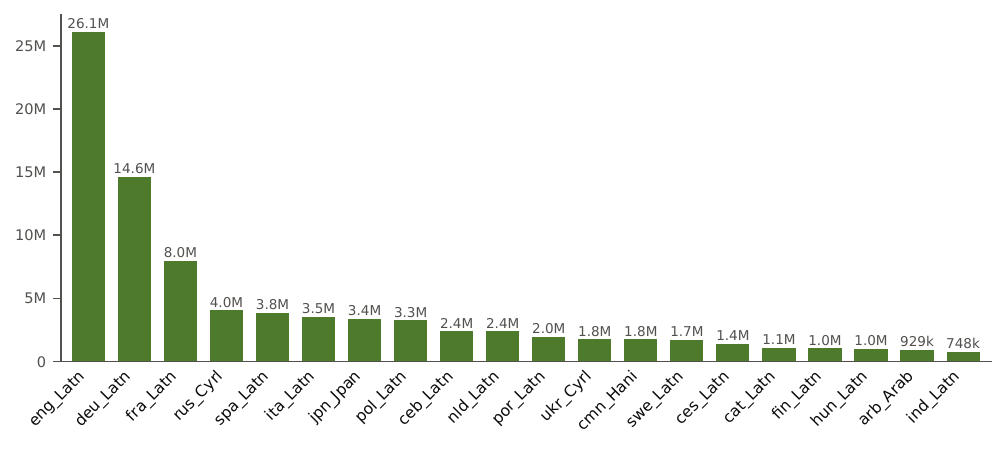}
  \caption{Number of sentences for the top 20 language labels (language+script). Our dataset includes 95 labels in 88 languages.}
  \label{fig:languages}
\end{figure}

The text was fetched differently depending on the source. For instance website pages were parsed with Trafilatura~\citep{trafilatura}, Wikipedia and Wikivoyage articles text was retrieved via the MediaWiki API~\citep{mediawikiapi}, and the mappers' descriptions were stored directly. While Wikipedia and Wikivoyage provided the edition's language, we had to detect it in the case of OSM descriptions and websites. Since descriptions are mostly short sentences as shown in Table~\ref{tab:lid-length}, we decided to use Lingua 2.2.0~\citep{lingua} to detect the descriptions' language with GlotLID v3~\citep{glotlid} as a fallback when Lingua is uncertain. Regarding websites, the language was detected using GlotLID v3 running on the whole page since Lingua is mostly accurate on short text. We normalize each language to ISO 639-3~\citep{iso6393} plus script (e.g. fra\_Latn). Figure~\ref{fig:languages} plots the top 20 languages in the corpus.

Given the imbalance in text length between the different sources considered  as showcased in Table~\ref{tab:lid-length}, we defined the text unit in our dataset at the sentence level. We selected \texttt{sat-3l-sm} (SaT)~\citep{sat} to segment our text across all sources restricting the splitting to the 85 languages the model is designed to cover.

\begin{table}[tbp]
\centering
\footnotesize
\setlength{\tabcolsep}{3.5pt}
\begin{tabular}{llrrrrrr}
\toprule
 & & & \multicolumn{3}{c}{Characters} & \multicolumn{2}{c}{Words} \\
\cmidrule(lr){4-6}\cmidrule(lr){7-8}
Source & Unit & $N$ & Median & P10--P90 & $\leq$50 & Median & P10--P90 \\
\midrule
OSM descriptions & tag value & 919,126    & 29    & 7--89       & 78.8\% & 4   & 1--13 \\
Websites         & page      & 1,077,600  & 1,127 & 280--4,464  & 1.6\%  & 165 & 38--654 \\
Wikipedia        & article   & 2,218,462  & 952   & 212--5,062  & 0.3\%  & 136 & 28--745 \\
Wikivoyage       & article   & 14,137     & 2,668 & 439--18,721 & 0.3\%  & 418 & 79--2,954 \\
\bottomrule
\end{tabular}
\caption{Length of the text unit at the language-identification stage, before
sentence splitting. Descriptions are single tag values (Lingua, GlotLID v3
fallback), websites are whole Trafilatura pages (GlotLID v3), Wikipedia and
Wikivoyage take the language of their edition.
Characters are Unicode code points and words are whitespace tokens.}
\label{tab:lid-length}
\end{table}

\begin{figure}[tbp]
  \centering
  \includegraphics[width=\textwidth]{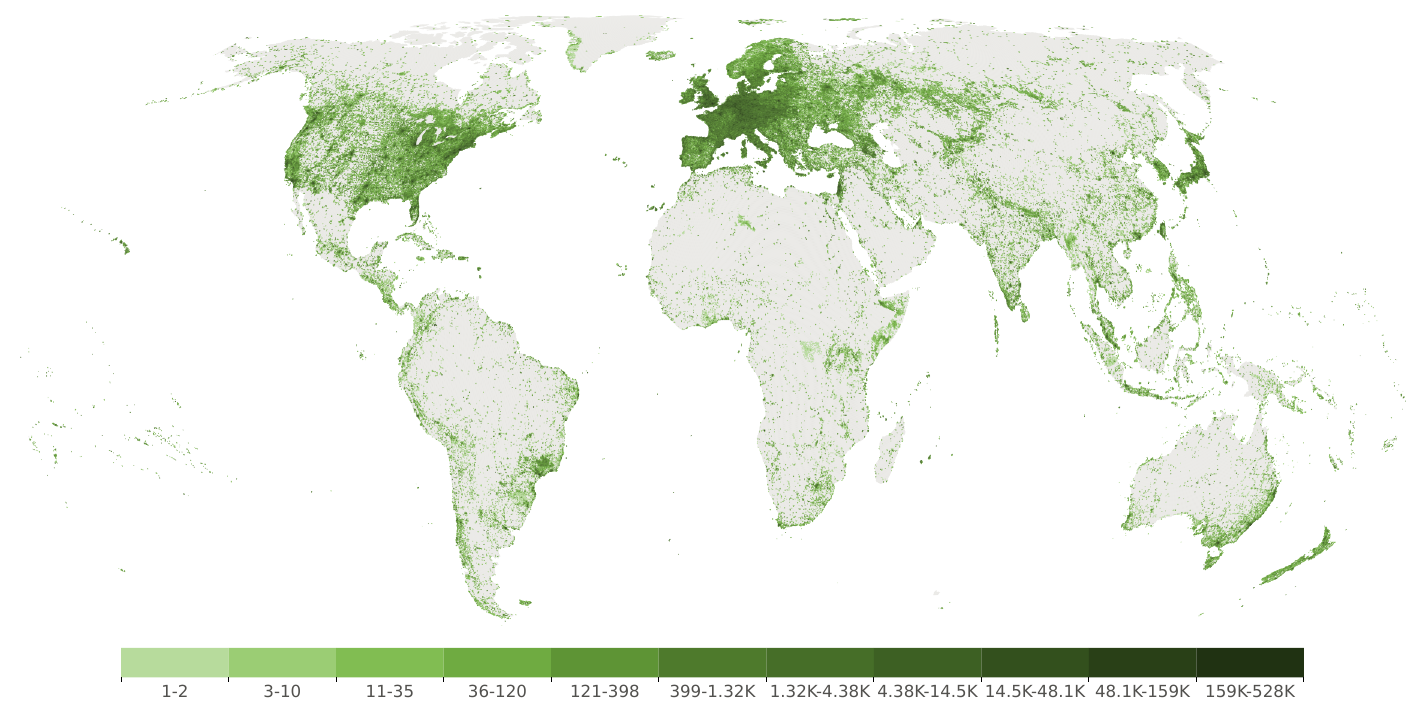}
  \caption{Geographic distribution of the internet corpus text.
    The map counts all 99,887,086 sentences, each at the point of its OpenStreetMap polygon
    (2,603,270 polygons, 88 languages), per H3 cell of resolution 5 (about 250\,km\textsuperscript{2}). The figure uses
     a log color scale. Light grey shows land with no sentence.}
  \label{fig:corpus-text-map}
\end{figure}

The resulting corpus contains 88 languages (95 language labels with script) instead of 85 because our ISO 639-3 labels distinguish varieties that SaT treats as one language (i.e. Mandarin and Cantonese (\texttt{cmn}/\texttt{yue}), Bokmål and Nynorsk (\texttt{nob}/\texttt{nno}), and Kurmanji and Sorani Kurdish (\texttt{kmr}/\texttt{ckb})). We also decided to drop any sentence with fewer than two letters as well as Wikipedia edit links and citation-only rows. Text in languages SaT does not cover is kept raw in the dataset. It is not part of the downstream pipeline and it is kept aside for audit and future work. Note that a document and therefore a resulting sentence can be attributed to several polygons. Some statistics about the resulting dataset after basic filtering and sentence splitting are outlined in Table~\ref{tab:sources}. We provide the geographic distribution of the text fetched at this stage in Figure~\ref{fig:corpus-text-map}.

\begin{table}[tbp]
\centering
\small
\begin{tabular}{lrrrr}
\toprule
Source & Polygons & Sentences & Words & Languages \\
\midrule
Websites         & 1,188,368 & 38,216,091 &   331,610,160 & 87 \\
Wikipedia        &   678,719 & 59,324,231 &   953,778,128 & 85 \\
Wikivoyage       &     5,802 &  1,304,851 &    19,642,877 & 26 \\
OSM descriptions &   895,403 &  1,041,913 &     5,313,539 & 83 \\
\midrule
Total            & 2,603,270 & 99,887,086 & 1,310,344,704 & 88 \\
\bottomrule
\end{tabular}
\caption{Text per source after sentence splitting.
Polygons are distinct OSM objects with at least one sentence. A polygon can have
text from several sources, so polygon counts do not sum to the total. Words are
whitespace tokens. Languages are ISO 639-3.}
\label{tab:sources}
\end{table}

\subsection{Relevance labeling}

At this stage, not every sentence tied to a polygon describes the land. Websites can be mixing opening hours and contact details while land descriptions of the place can be buried in the middle. We therefore label each sentence for whether it describes land use rather than removing it. This way we give freedom to users to choose their own trade-off or even repurpose the existing sentences for other topics since they stay grounded to a location.

\begin{figure}[tbp]
  \centering
  \includegraphics[width=0.75\linewidth]{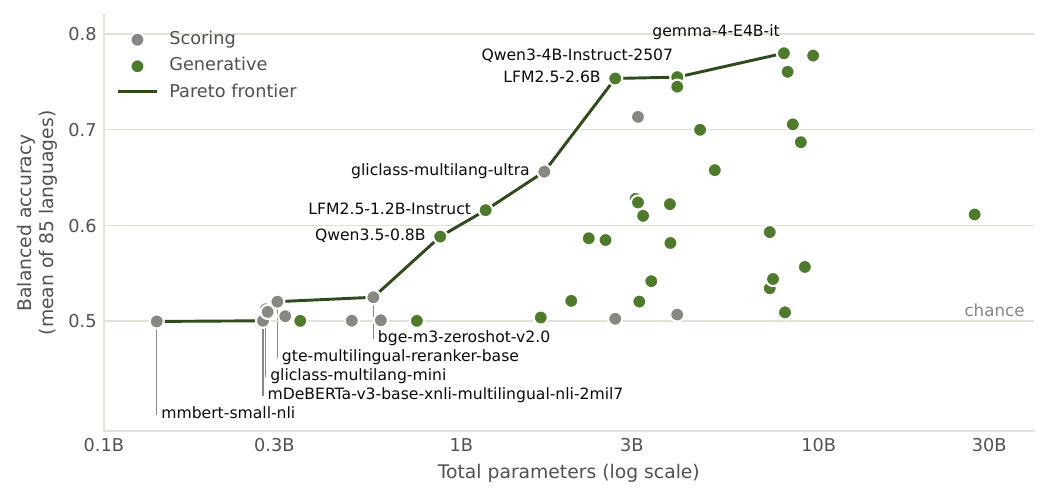}
  \caption{Results for the land use relevance benchmark. Each point is one labeler assessed. We plot the balanced accuracy averaged over the 85 languages (300 human-labeled English sentences, machine translated into 84 more languages) against its total number of parameters, as reported on the Hugging Face Hub (log scale). Green points are generative models, grey points are scoring models. The dark green line joins the Pareto frontier (models that no smaller model matches). The two labeling models of the corpus, LFM2.5-2.6B and gemma-4-E4B-it, both belong to the frontier.}
  \label{fig:pareto}
\end{figure}

To select the labelers, we built a benchmark of 300 human-labeled English sentences, machine-translated into 84 languages totaling 25,500 samples. These are the languages covered by SaT and on which we evaluated 52 labeler configurations. The benchmark was initially built as a set of 300 English sentences equally sampled from the three text sources we use and manually annotated by a human. This set is composed of 160 relevant sentences and 140 irrelevant. We then machine translated all sentences using gpt-5.6-luna~\citep{gpt56} at maximum reasoning through the Codex harness~\citep{codex} into the 84 other languages defining our scope. Given the size of the corpus, we kept two small models on the Pareto frontier of this benchmark, namely LFM2.5-2.6B~\citep{lfm25,lfm2} (balanced accuracy 0.75) and Gemma~4~E4B~\citep{gemma4} (balanced accuracy 0.78). Both models label every sentence across all languages, and we release their raw outputs alongside the labels. The prompt used for the labeling is available in~\ref{app:prompt}. The Pareto frontier of the human benchmark is displayed in Figure~\ref{fig:pareto}.

\begin{table}[tbp]
  \centering
  \small
  \begin{tabular}{lrrrr}
    \toprule
    & & \multicolumn{2}{c}{Relevant} & No answer \\
    \cmidrule(lr){3-4}
    Source & Sentences & LFM2.5 & Gemma & LFM2.5 \\
    \midrule
    Wikipedia       & 59,324,231 & 39.2\% & 44.7\% & 2.8\% \\
    Websites        & 38,216,091 & 18.7\% & 21.3\% & 4.8\% \\
    Wikivoyage      &  1,304,851 & 47.3\% & 54.4\% & 2.8\% \\
    OSM descriptions & 1,041,913 & 69.6\% & 78.4\% & 7.6\% \\
    \midrule
    Total           & 99,887,086 & 31.8\% & 36.2\% & 3.6\% \\
    \bottomrule
  \end{tabular}
  \caption{Share of sentences labeled relevant to land use per source, by LFM2.5 and by Gemma.
    No answer is the share with no usable label. Gemma gave a usable label to all but 181 sentences.
    The two models agree on 84.3\% of the 96,267,323 sentences that both labeled.}
  \label{tab:relevance-sources}
\end{table}

\begin{figure}[tbp]
  \centering
  \includegraphics[width=\textwidth]{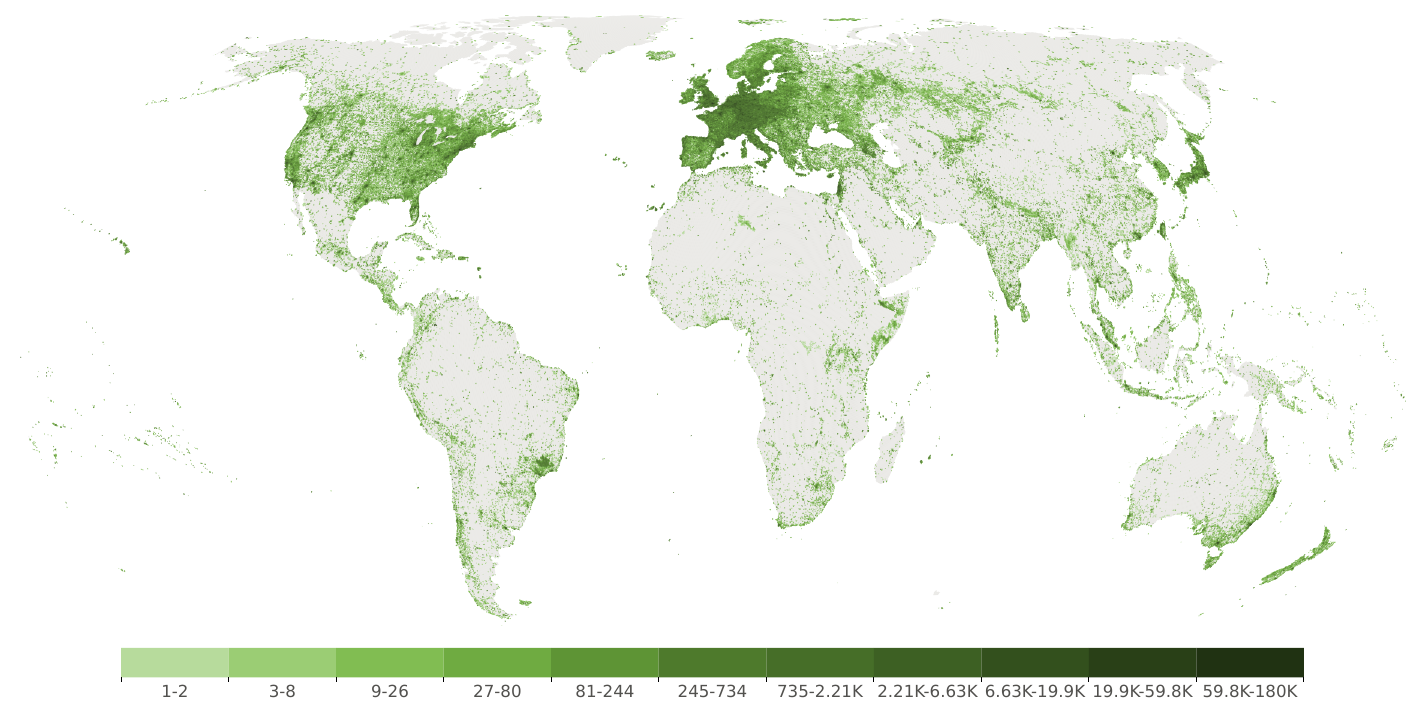}
  \caption{Geographic distribution of the land-use relevant text in the corpus with LFM2.5 as labeler.
    The map counts the 31,777,817 sentences (i.e. 31.8\% of the corpus).
    Each sentence is at the point of its OpenStreetMap polygon, per H3 cell of resolution 5
    (about 250\,km\textsuperscript{2}). We use a log color scale. Light grey shows land with no relevant sentence.}
  \label{fig:corpus-landuse-map}
\end{figure}

Across the full corpus of sentences, LFM2.5 marked 31.8\% of sentences as relevant and Gemma 36.2\%. We found 25.7\% of sentences were marked as relevant by both models, while 42.3\% had at least one relevant label.  Sentences for which a model returned no usable answer (3.62M for LFM2.5, 181 for Gemma) are kept and flagged rather than dropped. The geographic distribution of sentences marked relevant for land use by LFM2.5 is shown in Figure~\ref{fig:corpus-landuse-map}. Table~\ref{tab:relevance-sources} provides a breakdown per source of the share of sentences labeled as relevant for each labeler. 

\subsection{Translation and embeddings}

Despite the multilingual nature of our release, we also acknowledge that English is vastly used to conduct research. Therefore for each sentence, we also provide a machine translated version in English. In order to choose the translator, we benchmarked 17 open models ranging from 1.8B to 31B parameters on the corpus languages. To do so we chose 5 public test sets, namely FLORES+, NTREX-128, Tatoeba, WMT22 and WMT23~\citep{flores101,ntrex,tatoeba,wmt22,wmt23}. The resulting benchmark contained 730,445 segments and we scored the models with chrF++, COMET-22 and MetricX-24 against human references. More details are provided in~\ref{app:translation}. On this evaluation NLLB-200 3.3B~\citep{nllb} ranks second on chrF++, fourth on COMET-22 and fifth on MetricX-24 while using about a tenth of the parameters compared to the largest models. Since this model lies on the performance - model size Pareto frontier, we chose to use it as our translator using a greedy decoding setup. 

This translation process yields 73.2M translated sentences while 26.0M were already in English and 0.68M left untranslated since unsupported by NLLB. Rather than filtering translations and to keep our work reproducible and auditable, we decided to flag suspicious candidates. To do so, we use automatic checks, namely an output length out of proportion with the source (7.2\% of translated sentences), an output not identified as English (7.0\%), a copy of the source (1.4\%), a repetition loop (0.3\%) or a truncated output (0.6\%). We define an output length out of distribution if it falls outside a ratio of output words to source words of [0.33, 3.0]. A translation is identified as non English if GlotLID v3 top label for the output isn't eng\_Latn. Finally, the sentences flagged as relevant are embedded with \texttt{harrier-oss-v1-0.6b}~\citep{harrier} using an instruction asking for the land use or land cover described. These embeddings are also served in our dataset.

\section{Text from photos}

\begin{figure}[tbp]
  \centering
  \includegraphics[width=\linewidth]{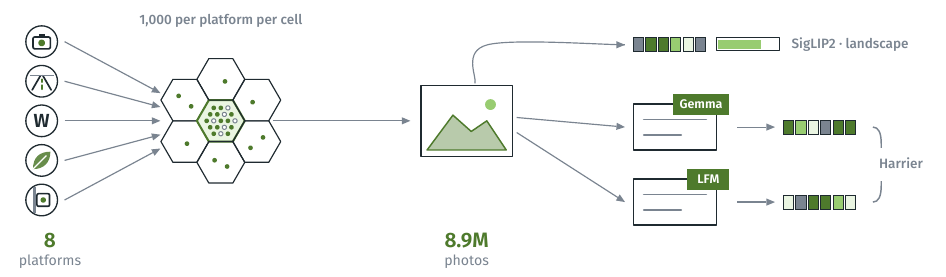}
  \caption{Overview of the captioning pipeline. We collect photos from eight platforms, capped at 1,000 per platform and per H3 cell (resolution 5). Each photo gets a SigLIP 2 embedding from which we derive a landscape score. Each photo also has two captions (from Gemma 4 E4B and LFM3-VL-2B) each embedded with harrier-oss-v1-0.6b.}
  \label{fig:photos-pipeline}
\end{figure}

The second component of PAMPA obtains text from geotagged photos by captioning them. Figure~\ref{fig:photos-pipeline} provides an overview of this process.

\subsection{Photo collection}

Since scraping internet text can only describe so much about the land, we also considered a second, complementary approach to derive geolocated text using another modality: descriptions of geotagged photos. Using internet and OSM text tend to favor places that people build, visit, or deem worth writing about. As a result ordinary fields or forests are described less often. Geotagged photos carry their own bias since they reflect places where people go but they also show the surrounding land. Depending on the platform, certain kinds of photographs reach less built environments (e.g. iNaturalist, camera traps). In our dataset, 29\% of the geotagged photos captioned by our pipeline fall in H3 cells (resolution 5) where the internet corpus has no sentence, each sentence being located at the center of the polygon it belongs to.

We collected images from 8 different platforms, namely Flickr~\citep{flickr}, Mapillary~\citep{mapillary}, Wikimedia Commons~\citep{wikimediacommons} (the photos listed in the Google Landmarks Dataset v2~\citep{gldv2}), iNaturalist~\citep{inaturalist} and 4 camera-trap sets (Snapshot USA~\citep{snapshotusa}, WildObs~\citep{wildobs}, iWildCam~\citep{iwildcam}, and Wildlife Insights~\citep{wildlifeinsights}). Since the distribution of data available geographically can vary substantially, we capped our photo retrieval by considering a maximum of 1,000 photos per platform in each H3~\citep{h3} cell at resolution 5 (about 250 km\textsuperscript{2}). This way we promote variety in our dataset without introducing too much bias towards overly photographed regions. A photo count breakdown per platform is provided in Table~\ref{tab:photos}.

\begin{table}[tbp]
\centering
\small
\begin{tabular}{llrr}
\toprule
Platform & Type & Photos & Max/cell \\
\midrule
Mapillary         & street-level   & 3,401,146 & 1,000 \\
Flickr            & photo sharing  & 2,537,997 &   533 \\
iNaturalist       & citizen science & 2,187,097 &  726 \\
Wikimedia Commons & media archive  &   765,178 & 1,000 \\
Snapshot USA      & camera trap    &     8,271 &   178 \\
WildObs           & camera trap    &     4,542 &   473 \\
Wildlife Insights & camera trap    &       696 &   126 \\
iWildCam          & camera trap    &       657 &   242 \\
\midrule
Total             &                & 8,905,584 &       \\
\bottomrule
\end{tabular}
\caption{Geotagged photos per platform. Max/cell is the largest number of
photos in one H3 cell (resolution 5). Density cap is 1,000.}
\label{tab:photos}
\end{table}

\subsection{Landscape score}

Our goal is to derive text from photos describing the surroundings of a given place (e.g. its habitat, its land use etc). However, not every geotagged photo shows land. We tackle this problem by scoring each photo with its SigLIP~2~\citep{siglip2} image embedding against one positive prompt (``a photo of a landscape'') and 23 negative ones (close-ups of animals, plants, people, text, signs, maps, views from a car, indoor scenes, blurred photos, and others). We define this score as the positive score times one minus the strongest negative score. The motivation being that one clear non-landscape cue is enough to lower the score. We store this metric as a flag and let the users choose their own cutoff. 

iNaturalist is the one exception for which we do filter. Most are close-ups of a plant or an animal, which say little about the land around them. Of 72.8M candidate photos, which we sampled at most 1,000 random photos per H3 cell, thresholding on a dedicated score kept only 2.19M (3\%). This score uses three landscape prompts (the positives) with eight specimen prompts (the negatives) on the SigLIP~2 embedding. Without it, specimen shots would fill the H3 cell budget leaving almost no room for landscape photos. Downstream, we treat iNaturalist like every other platform, with the same landscape score as others stored as a flag. Choosing one selection rule for all platforms is left for future work in this current version of the dataset. We also release the metadata and scores of the 72.8M iNaturalist photos, without the images.

\subsection{Photo captioning and annotations}

\begin{figure}[tbp]
  \centering
  \includegraphics[width=\linewidth]{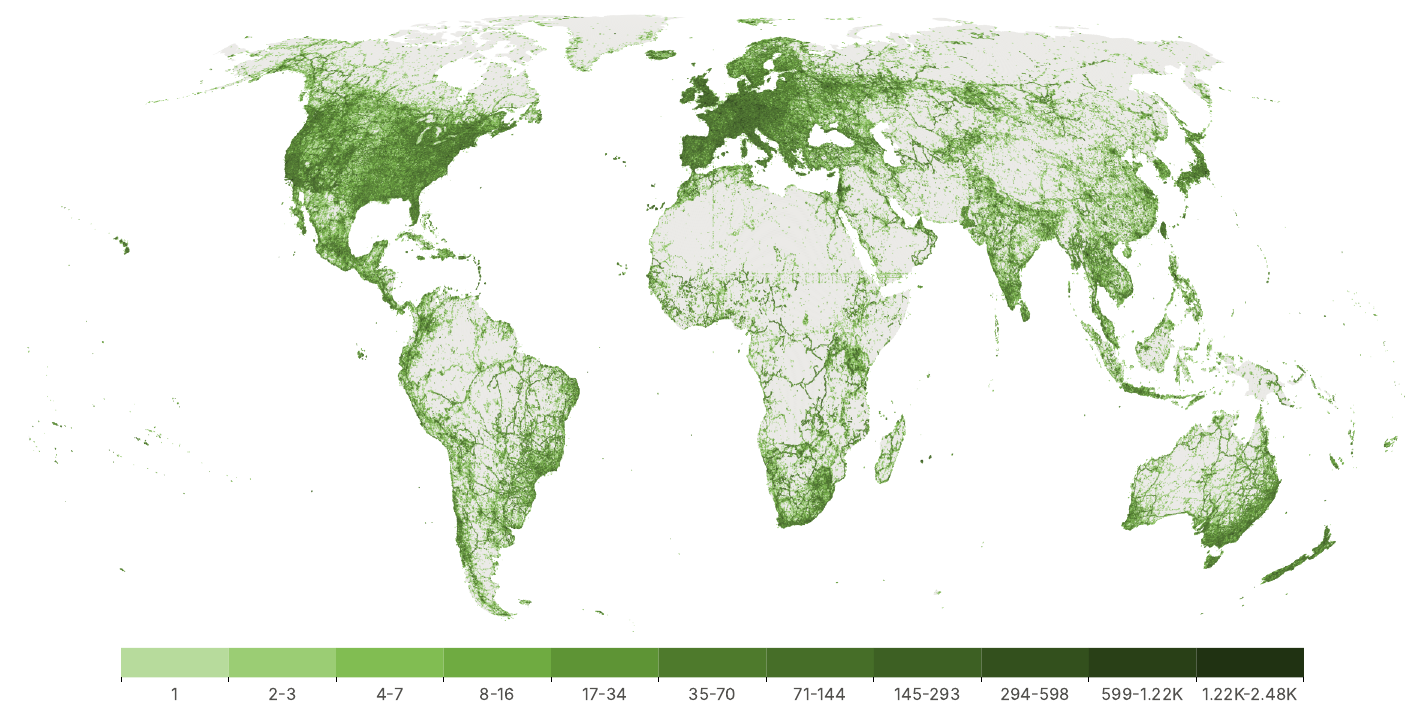}
  \caption{Geographic distribution of the captioned photos per H3 cell (resolution 5) across all eight platforms.
    There are 8,905,584 captioned photos.
    Light grey is land with no photo.}
  \label{fig:photos_caption_counts}
\end{figure}

Given geotagged photos, we then generate textual descriptions with Vision Language Models. At the scale of our data, we selected efficient captioner candidates, which were considered state of the art for their size at the time of experiments, namely: Gemma 4 E4B~\citep{gemma4} and LFM3-VL-2B~\citep{lfm3}. We compare both in Table~\ref{tab:captioners}. For each generated caption, we also provide a text embedding using \texttt{harrier-oss-v1-0.6b} (with a land use instruction). We also recorded the cosine similarity between the captions embeddings of Gemma and LFM as a measure of their agreement. The prompt used for captioning is available in~\ref{app:caption-prompt}. Figure~\ref{fig:photos_caption_counts} plots the geographic distribution of the captions across all platforms.

 We deemed relevant to flag certain photos collected based on some data exploration. We decided to flag rather than remove photos which may mislead downstream use, so users can filter as they need. A photo is flagged as a 360° image when it is twice as wide as high and its left and right edges join, 234,732 photos in total, 99\% coming from Mapillary. We also have location checks which flag invalid or broken GPS coordinates (0.06\%), coarsely rounded coordinates (0.23\%), photos stacked on one point (10.3\%), points more than 20\,km out to sea (0.06\%), and invalid timestamps (0.14\%). We extend these flags further by using the captions to identify views from an aircraft (0.08\%) and non-photographs such as maps or scans (0.20\%). 

\section{Dataset Assessment}
\subsection{Evaluation setup}\label{sec:assessment41}

\begin{figure}[tbp]
  \centering
  \includegraphics[width=0.8\linewidth]{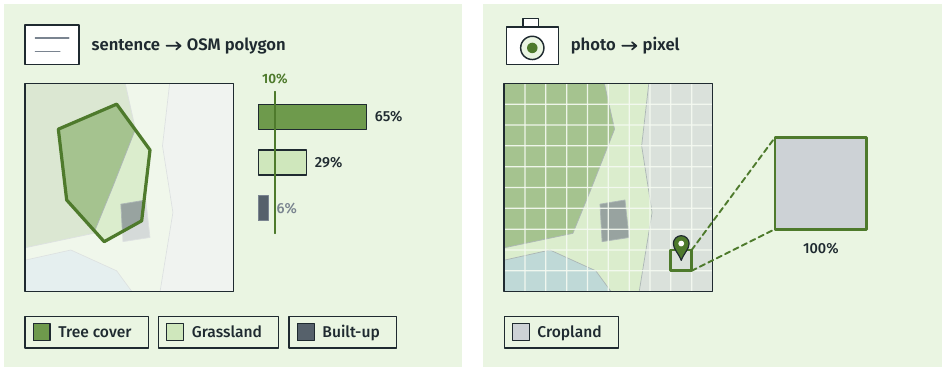}
  \caption{How the ground truth is built. \emph{Left:} a corpus sentence is tied to an OpenStreetMap polygon and receives every class covering at least 10\% of it (here Tree cover and Grassland are kept and Built-up, at 6\%, is dropped). \emph{Right:} a geotagged photo is a single point and inherits the one class of the pixel under it. The same rule is applied to the EUNIS and WorldCover maps.}
  \label{fig:ground-truth}
\end{figure}

Assuming that the text curated describes the Earth's surface faithfully, we should be able to derive some land characteristics from it. Hence, to assess how much signal about the land our text carries, we decided to focus on two complementary tasks: habitat and land cover mapping prediction. The former task is being evaluated via EUNIS~\citep{eunis_map} while the latter uses WorldCover~\citep{worldcover}. In both cases, the evaluation takes as input a piece of text associated with a place and predicts the underlying ground truth label. A corpus sentence is labeled with every class covering at least 10\% of the OpenStreetMap polygon it is tied to, hence a sentence can have several ground truth classes. A polygon too small to contain the center of a pixel takes the class of the pixel under its centroid. Geotagged photos having solely a pair of coordinates, they only inherit the single class of the pixel underlying the photo. Figure~\ref{fig:ground-truth} illustrates this ground truth selection.

We chose to perform predictions via two means, namely either using an LLM or a $k$-nearest-neighbor (KNN) algorithm. For the LLM, we decided to use \texttt{Qwen3.5-9B}~\citep{qwen35} in a zero shot setting. We justify this choice as taking a strong local model, independent from the models involved in the data pipeline itself. We use a prompt which lists every class of a given map and the model is tasked with naming all the classes likely to surround the place described by the input text, even when the textual description does not explicitly name them. After reasoning briefly, the LLM ends its answer with a single line holding the label identifiers which we parse. We keep the decoding greedy with a repetition penalty of 1.1, and turn off the thinking mode of the model. Since EUNIS organizes its levels hierarchically, we only infer the LLM at the finest level for each class so we can aggregate results at higher levels later on. The prompt used can be found in~\ref{app:assessment-prompt}.

\begin{figure}[tbp]
  \centering
  \includegraphics[width=0.8\linewidth]{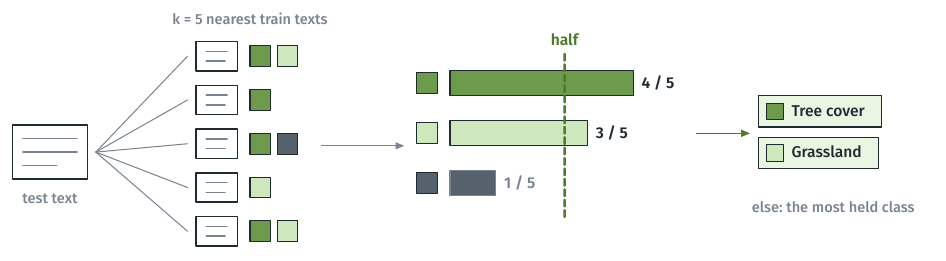}
  \caption{Nearest-neighbor vote, here with $k=5$. Each neighbor carries its own set of true classes. A class is predicted when at least half of the neighbors carry it, otherwise the single most carried class is predicted.}
  \label{fig:knn-vote}
\end{figure}

We complement this first evaluation with a $k$-nearest-neighbor classifier in order to avoid relying solely on an LLM which comes with its own limitations. Each text is embedded with \texttt{harrier-oss-v1-0.6b}~\citep{harrier} (using a land use instruction). For each test text, we retrieve the $k$ training texts with the most similar embeddings. The ground truth of these training samples is known. We use these $k$ neighbors to determine the class we attribute to the test sample: we predict every class that at least half of these neighbors have. If no class reaches half, we predict the most frequent class among them. We provide an illustration of this vote in Figure~\ref{fig:knn-vote}. To quantify the impact of the number of neighbors, we perform this evaluation with $k \in \{1, 5, 10, 25, 50\}$.

\begin{figure}[tbp]
  \centering
  \includegraphics[width=0.8\linewidth]{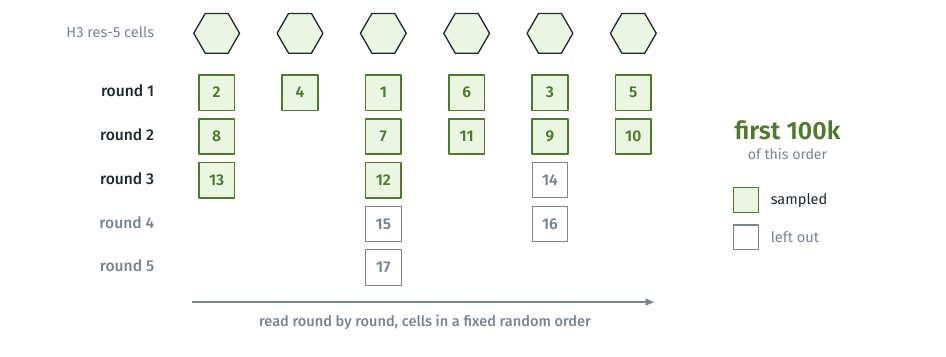}
  \caption{Round-robin sampling over H3 resolution-5 cells. Texts are shuffled within each cell with a fixed seed. Each round takes one text from every cell that still holds texts, visiting the cells in a fixed random order. The evaluation set is the first 100,000 texts of this order.}
  \label{fig:round-robin}
\end{figure}

We built the evaluation set by sampling 100{,}000 texts in a round-robin fashion over H3 cells at resolution 5. Each round takes one text from every cell that still has texts left, and only sentences written in English and tied to exactly one polygon are considered (the translation comparison also uses sentences translated into English). Figure~\ref{fig:round-robin} illustrates this order.

\begin{figure}[tbp]
  \centering
  \includegraphics[width=0.8\linewidth]{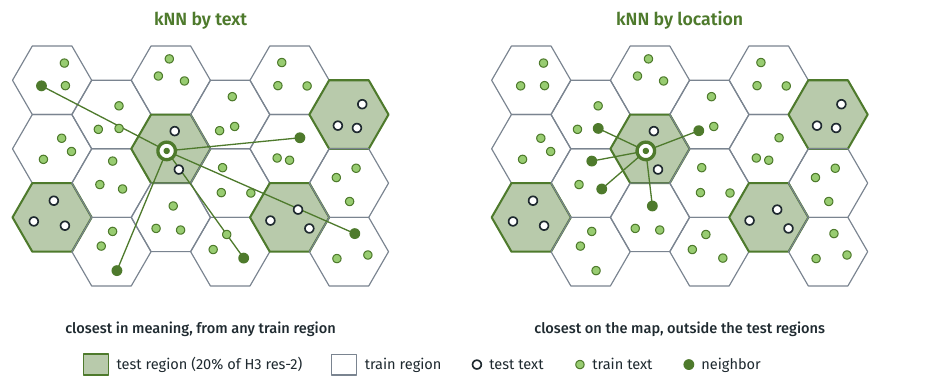}
  \caption{Held-out regions and the two nearest-neighbor methods. A seeded 20\% of the H3 resolution-2 cells holding sampled texts are test regions (shaded). A test text (ringed) takes its neighbors only among the sampled texts of the other regions, either the closest by Harrier embedding (left) or the closest by great-circle distance (right, the location-only baseline). Shown with $k=5$.}
  \label{fig:heldout-knn}
\end{figure}

\begin{figure}[tbp]
  \centering
  \includegraphics[width=\textwidth]{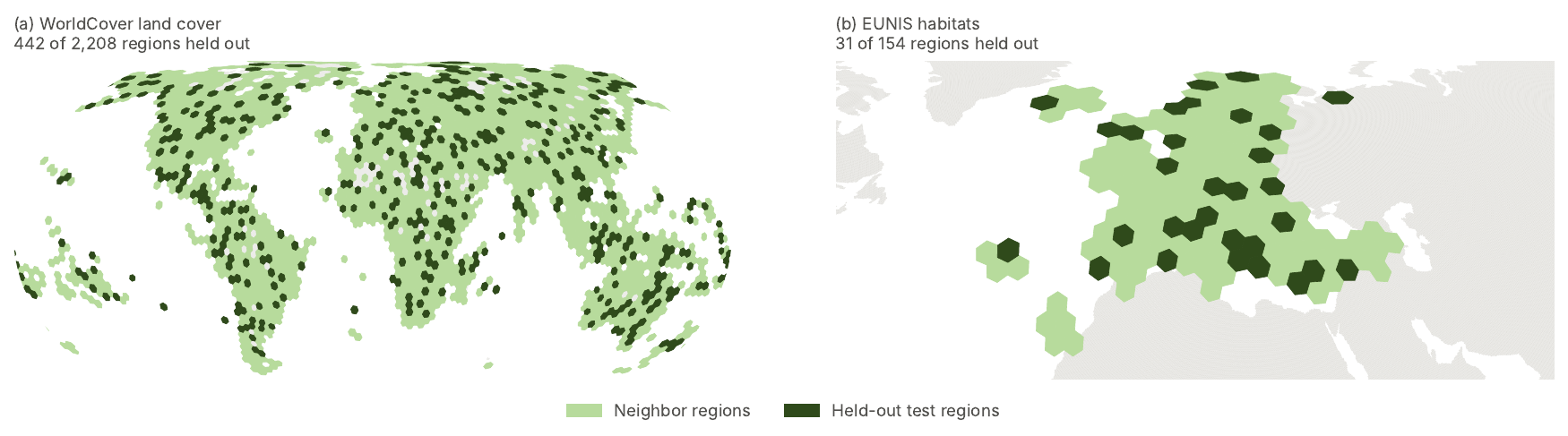}
  \caption{Held-out test regions of the evaluation. The Earth is cut into H3 resolution-2 cells (about 87,000\,km$^2$ each), and a seeded 20\% of the cells that hold sampled texts are held out as test regions (dark green). Nearest neighbors learn only from texts in the other regions (light green), and every method is scored on the texts of the held-out regions. (a)~WorldCover land cover, 442 of 2,208 regions held out. (b)~EUNIS habitats, 31 of 154 regions held out.}
  \label{fig:heldout}
\end{figure}

Since spatial leakage could compromise this assessment, we group texts by H3 cell at resolution~2~\citep{h3} and we hold out 20\% of these regions for test which Figure~\ref{fig:heldout} showcases. Test texts are the sampled texts inside these regions, while training texts are the other sampled texts of the pool outside them, without those identical to a test text. This ensures that neighbors always come from other regions which is necessary if we want to evaluate the signal our text carries without simply relying on distance between neighbors. Figure~\ref{fig:heldout-knn} shows where the neighbors of a test text can come from.

Nearby places tend to share the same land cover and therefore part of what the nearest neighbors capture may simply be geography. Even though we already tackle spatial leakage in our evaluation itself, we consider a location-only baseline which skips text altogether. This baseline uses the same $k$-nearest-neighbor method, but its neighbors are the training texts closest to it on the map in great-circle distance, measured between the centers of their H3 resolution-5 cells. We also consider a majority class baseline (a candidate predicting solely the most frequent true class at the finest level) and we report 95\% confidence intervals from 1{,}000 bootstrap resamples of the texts.

Neither baseline reads the text and they should be viewed as reference points instead of competing methods. Scoring above these baselines may suggest that the text carries signal about the land but it does not guarantee text quality in absolute terms. We mainly use our evaluation to check the choices made while building the dataset and compare our methods relative to each other (e.g. comparing two different captioners). Along with micro F1, we also report macro F1 in order to ensure that rare classes weigh as much as the most frequent ones. 

\begin{figure}[tbp]
  \centering
  \includegraphics[width=\linewidth]{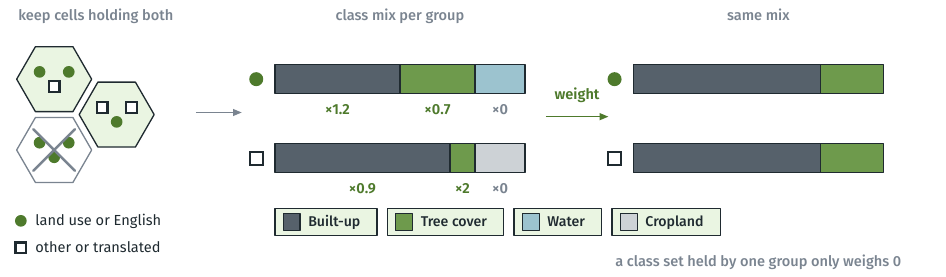}
  \caption{We compare two groups of sentences: those labeled relevant for land use against others, and English against machine-translated ones. Only H3 resolution-5 cells holding texts of both groups are kept. Each text is then reweighted to ensure the same class mix in both groups.}
  \label{fig:fair-pairs}
\end{figure}

For each of the two labelers, we also compare the impact of machine translation as well as the land-use labeling. To do so, we consider two pairs: non-English text translated into English compared with original English text, as well as sentences labeled as relevant for land-use and other sentences. Since this assessment involves comparing different text descriptions and therefore may compromise our assessment, we try to maximize fairness by keeping only H3 cells at resolution 5 that hold texts of both groups as a motivation of comparing text describing similar places. We also account for ground truth class distribution which can be different within a pair. For the sake of illustration, we could imagine original English sentences describing mostly urban areas while machine translated ones could be more about forests. To counter this effect, we adjust each pair to the same class mix by weighting each text by the share of its set of level-1 true classes across both groups divided by its share in its own group. A class set found in only one group gets a weight of zero. This ensures that our results describe the same class mix. Figure~\ref{fig:fair-pairs} summarizes how we weight classes.

We also use this assessment to compare the two captioners. In this setup, both described the exact same photos, we therefore score their captions on the same held-out set. For the nearest neighbors, each captioner relies on its own captions as training texts. We report the difference in micro and macro F1 between both captioners with a 95\% confidence interval from 1{,}000 paired bootstrap resamples of the photos. We deem a captioner outperforming the other when this interval excludes zero.

Finally, we break down the sentence results by text source, namely Wikipedia, websites and mappers' descriptions. Since each source describes different places, we also adjust them to the same class mix with the reweighting described above. This time we chose not to restrict the comparison to the same H3 cells since too few of them hold several sources. For the nearest neighbors, training samples come from all sources, mostly Wikipedia (73\% of the training texts on EUNIS and 62\% on WorldCover). To assess the difference between two sources, we report 95\% confidence intervals from 1{,}000 bootstrap resamples of the test regions.

\subsection{Results}

\begin{figure}[tbp]
  \centering
  \includegraphics[width=\linewidth]{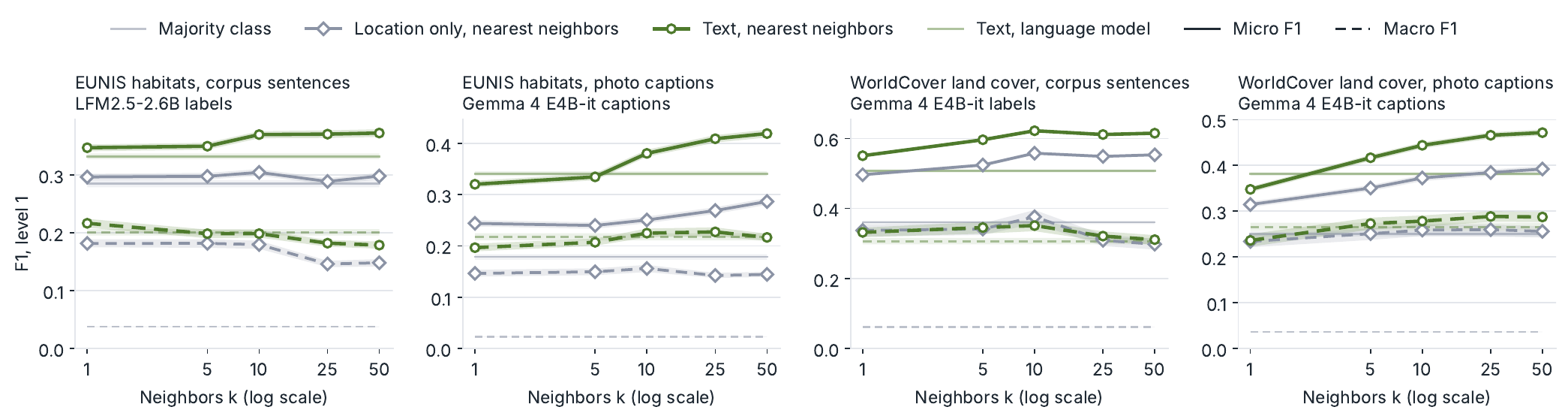}
  \caption{Level-1 micro F1 (solid) and macro F1 (dashed) against the number of nearest neighbors $k$, for the pool of each evaluation where the language model scores highest. Green markers are the nearest neighbors by text, grey markers the nearest neighbors by location only. The language model (green) and the majority class (grey) do not depend on $k$ and are drawn as flat lines. Bands are 95\% bootstrap intervals. All methods are scored on the same held-out test texts (17.6k--20k per eval). Held-out test regions are 20\% of the H3 resolution-2 cells holding texts, drawn with a fixed seed. }
  \label{fig:evals_knn_llm}
\end{figure}

 It is important to note that the ground truth used in this evaluation is skewed. Table~\ref{tab:imbalance} reports the level-1 classes of the four pools shown in Figure~\ref{fig:evals_knn_llm}. Built-up areas span 51.1\% of the corpus sentences assessed for WorldCover. Meanwhile other classes like mangroves appear for only 0.4\% of them. We observe a similar pattern for EUNIS with urban areas found for 36.2\% of the sentences while transitional waters only appears in 0.7\% of sentences.

\begin{table}[tbp]
\centering
\small
\footnotesize\setlength{\tabcolsep}{4pt}
\begin{tabular}{@{}ll lr lr@{}}
\toprule
Map & Texts & Most frequent & \% & Least frequent & \% \\
\midrule
EUNIS (13 classes)      & Sentences & Urban                       & 36.2 & Transitional waters        & 0.7 \\
                        & Captions  & Vegetated man-made habitats & 28.8 & Littoral biogenic habitats & 0.7 \\
\addlinespace
WorldCover (11 classes) & Sentences & Built-up                    & 51.1 & Mangroves                  & 0.4 \\
                        & Captions  & Tree cover                  & 25.9 & Mangroves                  & 0.1 \\
\bottomrule
\end{tabular}
\caption{Level-1 ground truth of the four pools shown in Figure~\ref{fig:evals_knn_llm}, across the 100,000 sampled texts of each pool. A sentence receives every class covering at least 10\% of its polygon, therefore its shares do not sum to 100\%. A photo receives the single class of its pixel.}
\label{tab:imbalance}
\end{table}

In Figure~\ref{fig:evals_knn_llm} we report the level-1 F1 of every method against $k$ on the held-out regions of Figure~\ref{fig:heldout}. Nearest neighbors by text beat both the majority class and the location-only baseline in micro F1, in all four evaluations and for every $k$. We also note that the location-only baseline beats the majority class baseline in most settings, and by a wide margin on macro F1. This observation strongly supports the geographic signal present in the data since nearby places tend to share similar habitats and land cover. Our text adds information on top of this signal. 

The language model does not rely on training samples but still manages to beat the majority class baseline across evaluations. However KNN still beats the LLM in most settings. Our results also show that a larger $k$ substantially improves performance on micro F1 for captions while it levels off on sentences after $k=10$. Macro F1 either degrades or barely improves with $k$, except for captions on WorldCover (0.236 at $k=1$ against 0.289 at $k=25$).

\begin{figure}[tbp]
  \centering
  \includegraphics[width=\linewidth]{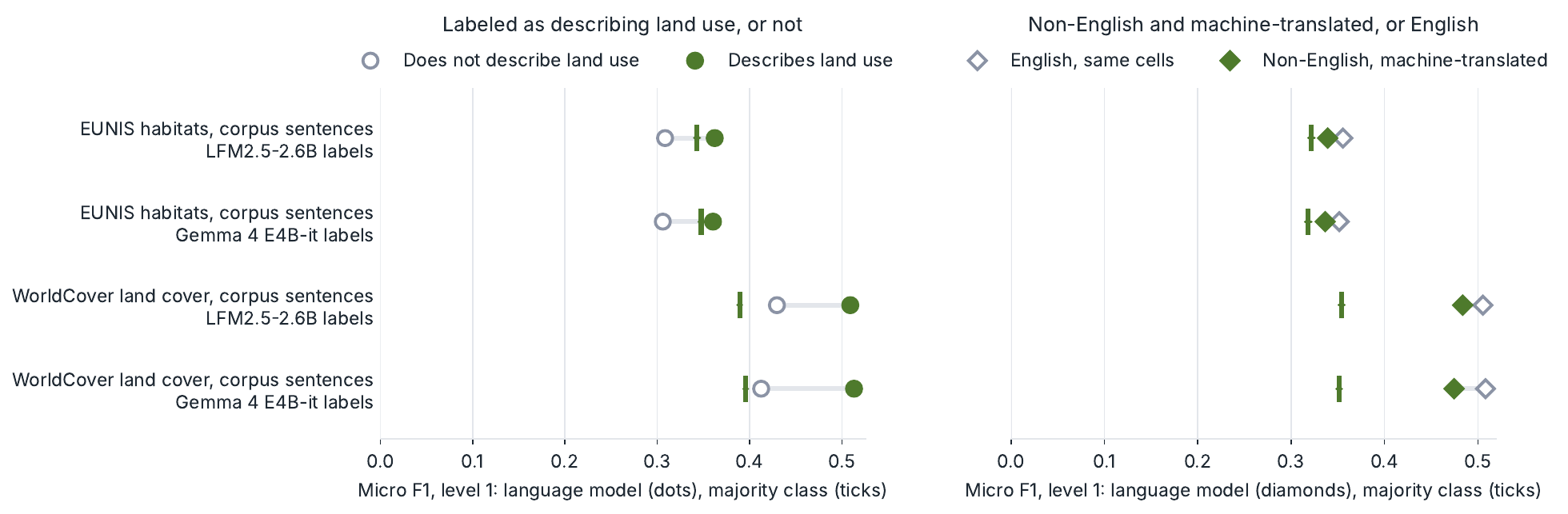}
  \caption{Level-1 micro F1 of the language model on land-use relevant sentences versus others, and on non-English machine-translated versus English sentences, for each labeler. Within each pair, only texts in H3 resolution-5 cells holding both groups are kept, and each text is reweighted so both groups have the same class mix. Each group sits beside its majority-class baseline. The error bars are 95\% bootstrap intervals.}
  \label{fig:evals_landuse_translation}
\end{figure}

Figure~\ref{fig:evals_landuse_translation} reports the micro F1 of the language model for two pairs of sentence groups, with the same cells and class mix as described in Section~\ref{sec:assessment41}. Since the language model does not learn from any text, this comparison uses all the sampled texts and not only the held-out ones. Captions do not carry any land use label, and therefore are skipped in this specific evaluation. Across all four comparisons, sentences identified as relevant for land use outperform other sentences. The gain ranges from $+0.054$ on EUNIS (0.362 against 0.308 with LFM2.5 labels, 0.360 against 0.306 with Gemma labels) to $+0.101$ on WorldCover with Gemma labels (0.513 against 0.412). On EUNIS, the other sentences underperform their majority class while land use relevant sentences stay above it. These results indicate that our labeling pipeline carries important signal for text describing the land. Nearest neighbors by text point in the same direction at $k = 25$, with a smaller gain for land-use relevant sentences (+0.008 to +0.031, with an interval including zero on EUNIS with LFM2.5 labels).

The translation comparison is performed on sentences flagged as relevant for land use only. We quantify a mild degradation in performance on translated sentences against original English sentences. Despite lower performance, translated sentences still score above their majority baseline. It is however important to note that this degradation may be attributable to other factors than the translation alone since the texts compared are different.

\begin{figure}[tbp]
\centering
\includegraphics[width=0.85\linewidth]{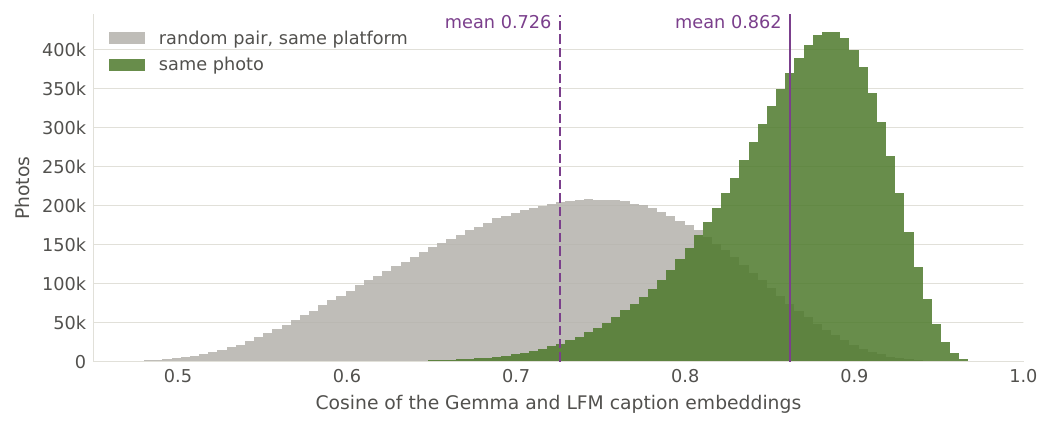}
\caption{Agreement between the two captioners. Cosine similarity between the Harrier embeddings of the Gemma~4 E4B and LFM3-VL-2B captions of the same photo (green), against random pairs of photos from the same platform (grey). Captions of the same photo agree far more than chance (mean 0.86 against 0.73 for random pairs). }
\label{fig:caption-agreement}
\end{figure}

In order to build confidence regarding the captions generated from the geotagged photos, we would expect the two captioners to converge on a substantial semantic share of captions. One way to assess this agreement is to compute the cosine similarity between the caption embeddings for the two captioners. Figure~\ref{fig:caption-agreement} showcases the distribution of this similarity between two captions of the same photo compared with two random photos instead. The mean cosine similarity jumps from 0.73 between two random photos to 0.86 between the same photos. This result indicates a higher similarity between the Gemma and LFM captions when describing the same photo. 

\begin{table}[tbp]
\centering
\footnotesize
\setlength{\tabcolsep}{4pt}
\begin{tabular}{@{}lcccc@{}}
\toprule
 & \multicolumn{2}{c}{EUNIS} & \multicolumn{2}{c}{WorldCover} \\
\cmidrule(lr){2-3}\cmidrule(l){4-5}
Captions & Micro F1 & Macro F1 & Micro F1 & Macro F1 \\
\midrule
\multicolumn{5}{@{}l}{\emph{No text}} \\
Majority class & 0.179 & 0.023 & 0.251 & 0.036 \\
Location-only  & 0.269 & 0.142 & 0.384 & 0.260 \\
\addlinespace
\multicolumn{5}{@{}l}{\emph{Nearest neighbors by text}} \\
Gemma 4 E4B & 0.409 & 0.228 & 0.466 & 0.289 \\
LFM3-VL-2B  & 0.414 & 0.219 & 0.470 & 0.281 \\
Gemma $-$ LFM & $-0.004$ & $+0.009$ & $-0.004$ & $+0.007$ \\ 95\% interval & [$-0.011$, $+0.002$] & [$-0.001$, $+0.018$] & [$-0.011$, $+0.002$] & [$-0.003$, $+0.018$] \\
\addlinespace
\multicolumn{5}{@{}l}{\emph{Language model}} \\
Gemma 4 E4B & 0.341 & 0.218 & 0.381 & 0.266 \\
LFM3-VL-2B  & 0.324 & 0.205 & 0.358 & 0.252 \\
Gemma $-$ LFM & $\mathbf{+0.017}$ & $\mathbf{+0.013}$ & $\mathbf{+0.024}$ & $\mathbf{+0.014}$ \\ 95\% interval & [$+0.013$, $+0.022$] & [$+0.006$, $+0.020$] & [$+0.020$, $+0.027$] & [$+0.003$, $+0.024$] \\
\bottomrule
\end{tabular}
\caption{The two captioners on the same held-out photos (17,610 for EUNIS, 19,993 for WorldCover), at level 1 and $k=25$. Brackets give the 95\% interval of the difference, from 1,000 paired bootstrap resamples of the photos. Differences are computed before rounding. Bold marks the differences whose interval excludes zero.}
\label{tab:captioners}
\end{table}

However, this agreement does not tell which captioner describes the land better. In order to assess this, we compare results from both captioners in Table~\ref{tab:captioners}. In the evaluation setting where we use a language model to predict classes, Gemma captions always outperform LFM captions. In the case of nearest neighbors, we cannot draw a similar conclusion since all intervals include zero. It therefore seems that Gemma captions are easier to interpret for a language model while both captioners carry similar signal once embedded.

Finally, in Table~\ref{tab:sources-eval} we break down the sentence results of Figure~\ref{fig:evals_knn_llm} by text source.
Raw scores are not comparable since the majority class alone varies substantially per source (0.505 on websites against 0.354 on Wikipedia for WorldCover). We also note that across all sources and both maps, nearest neighbors always outperform the language model and both baselines. The language model beats the majority class everywhere except on EUNIS websites (0.314 against 0.328). This suggests that the signal is not tied to a single source.

When adjusted to the same class mix, nearest neighbors on WorldCover reach a higher micro F1 on Wikipedia than on websites (by 0.088, 95\% interval [0.064, 0.115]). The same conclusion holds true when compared to mappers' descriptions (by 0.083, 95\% interval [0.060, 0.107]). It is however important to note that part of this gap comes from the places themselves (each source describes different places). This can be noticed also through the location-only baseline which drops by about 0.04 on these two sources. On EUNIS, it is less straightforward to conclude similarly since intervals include zero. On either map with the language model as predictor, micro F1 between sources does not differ clearly enough to distinguish a winning candidate.

\begin{table}[tbp]
\centering
\footnotesize
\setlength{\tabcolsep}{4pt}
\begin{tabular}{@{}lrccccccc@{}}
\toprule
 & & \multicolumn{4}{c}{As sampled} & \multicolumn{3}{c}{Same class mix} \\
\cmidrule(lr){3-6}\cmidrule(l){7-9}
Source & Texts & Majority & Location & Neighbors & LLM & Location & Neighbors & LLM \\
\midrule
\multicolumn{9}{@{}l}{\emph{EUNIS}} \\
All sentences & 18,552 & 0.285 & 0.289 & 0.371 & 0.332 & -- & -- & -- \\
Wikipedia & 14,297 & 0.283 & 0.290 & 0.382 & 0.338 & 0.312 & 0.404 & 0.338 \\
Websites & 3,100 & 0.328 & 0.279 & 0.348 & 0.314 & 0.289 & 0.347 & 0.318 \\
OSM descriptions & 769 & 0.275 & 0.274 & 0.342 & 0.336 & 0.297 & 0.393 & 0.362 \\
\addlinespace
\multicolumn{9}{@{}l}{\emph{WorldCover}} \\
All sentences & 19,436 & 0.360 & 0.549 & 0.611 & 0.507 & -- & -- & -- \\
Wikipedia & 11,878 & 0.354 & 0.554 & 0.626 & 0.511 & 0.566 & 0.642 & 0.506 \\
Websites & 5,266 & 0.505 & 0.550 & 0.617 & 0.519 & 0.524 & 0.554 & 0.498 \\
OSM descriptions & 1,982 & 0.309 & 0.496 & 0.504 & 0.457 & 0.521 & 0.560 & 0.513 \\
\bottomrule
\end{tabular}
\caption{Level-1 micro F1 per text source, on the held-out sentences of Figure~\ref{fig:evals_knn_llm}, with $k=25$. \emph{As sampled}: each source with its own majority class. \emph{Same class mix}: texts are reweighted so that the three sources share the same true classes, hence the same majority-class score (0.325 on EUNIS, 0.374 on WorldCover). Wikivoyage has fewer than 400 test sentences per map and is only counted in the first row of each map.}
\label{tab:sources-eval}
\end{table}

\section{Limitations}\label{sec:limitations}

It is important to note that this preliminary work carries significant limitations. Since our dataset was constructed from internet sources, it naturally inherits their biases such as language and geographic imbalance. The text coverage is also highly unequal by sources, with Wikipedia dominating most of the dataset.

We used off-the-shelf language detectors and did not assess their reliability on our data, which is a shortcoming to keep in mind while using this dataset. Similarly, the language detection method we used is not proven perfect. For instance in the case of websites, each sentence inherits the language detected at the page level. This process may cause some inconsistencies (e.g. an English line on a Hindi page may be tagged as Hindi). 

Our assessment also comes with several limitations. For example we only used a single Large Language Model with a single prompt, which may lead to limited results depending on the corpora this model was trained on. Pairing another LLM in this evaluation may prove results to be more robust. Another issue is the EUNIS and WorldCover maps we used as ground truth which can be noisy and provide dated labels. Nothing ensures that the text retrieved for a place describes an environment matching the true label given a temporal inconsistency. For the sake of illustration, we could have a text describing a forest, while its ground truth labels are indicating a cropland, because the forest was cleared after the text was written. Geolocation can also be imprecise since a sentence tied to a polygon may be describing a landmark outside of it and a photo is labeled based on the map pixel under its coordinates even though it may show features of a further distant landscape. As a result, part of the errors we measure may come from the geolocation or the label assigned to the text rather than its content.

We also did not assess nearest neighbors trained on one source at a time but rather multiple sources in the training set. Hence, our results per source describe how each source performs within the whole dataset rather than on its own.

\section{Conclusion}

We introduced PAMPA, an open and multilingual dataset of 118M geolocated texts meant to describe the land.  It includes 99.9M sentences in 88 languages tied to 2.60M OpenStreetMap polygons, and 17.8M captions of 8.9M geotagged photos from eight platforms, written by two vision-language models.  On spatially held-out regions, nearest neighbors on our dataset predict EUNIS habitats and ESA WorldCover classes better than baselines that ignore the text.  Sentences labeled relevant to land use carry more signal across our evaluations than the others. We also assess our machine translation stage which costs little in performance. Breaking down results per source shows that each source carries land use signal while caption quality depends on the VLM considered. We acknowledge that the dataset version released in this preprint is solely a first milestone. This data release may come with several issues, some of which are already tracked in our GitHub repository. We intend to fix these shortcomings in later versions. We also welcome contributions to our work.

\section*{Data and code availability}\label{sec:data}

\paragraph{Datasets.} All data is made public on the Hugging Face Hub. We cite fixed tags so that every number in this paper stays reproducible. 

\begin{itemize}
\item \textbf{Corpus}: 99.9M sentences in 88 languages tied to 2.60M OpenStreetMap polygons, with two land-use relevance labels, English translations and embeddings~\citep{pampa_corpus}, \url{https://huggingface.co/datasets/NoeFlandre/PAMPA-Corpus}, tag \texttt{v5.4}.

\item \textbf{Geotagged photos}: captions and metadata of the photos~\citep{pampa_photos}, \url{https://huggingface.co/datasets/NoeFlandre/PAMPA-Photos}, tag \texttt{v4.1.3}.

\item \textbf{Assessment}: 20 evaluation pools (corpus sentences and photo captions) scored against EUNIS habitats and ESA WorldCover with a language model, nearest neighbors, location-only and the majority class, on the same held-out regions~\citep{pampa_assessment}, \url{https://huggingface.co/datasets/NoeFlandre/PAMPA-Assessment}, tag \texttt{v2.3}.

\item \textbf{OpenStreetMap input}: the 386 Geofabrik extracts~\citep{pampa_pbf}, \url{https://huggingface.co/datasets/NoeFlandre/osm-geofabrik-raw-pbf-extracts}, tag \texttt{v1.4}.

\item \textbf{iNaturalist landscape filtering}: 72.8M iNaturalist photos scored with SigLIP~2 to select scene views for the photo set~\citep{pampa_inat}, \url{https://huggingface.co/datasets/NoeFlandre/inat-landscape-filtering}, tag \texttt{v2.0.1}.

\item \textbf{Photos explorer}: an interactive map and text search over a 461,702-photo sample of the photo set, with each photo's license, credit and two captions~\citep{pampa_photos_explorer}, \url{https://huggingface.co/spaces/NoeFlandre/PAMPA-Photos-Explorer}, revision \texttt{bcb4908}.

\item \textbf{Corpus explorer}: an interactive world map and multilingual search over the corpus' land-use sentences, in 88 languages, each tied to its place~\citep{pampa_corpus_explorer}, \url{https://huggingface.co/spaces/NoeFlandre/PAMPA-Corpus-Explorer}, revision \texttt{ff5ac53}.

\item \textbf{Code}: the full pipeline (corpus, photos, assessment) and every dataset, figure and result in this report, as one monorepo~\citep{pampa_code}, \url{https://github.com/NoeFlandre/PAMPA}, tag \texttt{v3.3.0}.
\end{itemize}

\paragraph{Licenses.} The EUNIS habitat map~\citep{eunis_map} and ESA WorldCover~\citep{worldcover} used as ground truth are under CC~BY~4.0. Every photo keeps its own license, recorded per row in our dataset. The 2.13M photos whose license does not allow redistribution keep their links, captions and embeddings, but the images are not shared. OpenStreetMap data (polygons, tags and mappers' descriptions) is under the Open Database License (ODbL~1.0), \copyright{} OpenStreetMap contributors. Wikipedia and Wikivoyage text is under CC~BY-SA~4.0, and each sentence links to the exact article revision for attribution. Website text remains the property of its owners and extracts are shared for research purposes only. Machine translations keep the license of their source text. Anyone can ask for content to be removed by opening a discussion on the corresponding Hugging Face dataset.

\paragraph{Compute and funding.} All workloads ran on GPUs (relevance labeling, translation,
embeddings, photo captioning and evaluation). To this end, we relied on the Grid'5000 (\url{https://www.grid5000.fr}) infrastructure across seven sites, on NVIDIA GPUs (including T4, A100, A40, L40, A5000, Quadro RTX 6000, RTX 2080 Ti, L40S, L4, H100 and RTX PRO 6000). We estimate the total at about 8{,}650 GPU-hours, out of which relevance labeling with LFM2.5 and Gemma~4 accounts for roughly 79\%. This work is funded by the French National Research Agency (ANR) through the GEO-ReSeT project (grant ANR-23-IAS1-0002).

\section*{Acknowledgements}

 We thank the OpenStreetMap, Wikipedia and Wikivoyage contributors, as well as communities of Flickr, Mapillary, Wikimedia Commons, iNaturalist and the camera-trap endeavors whose open data made this work possible. 

\bibliographystyle{unsrtnat}
\bibliography{references}

\clearpage
\appendix
\renewcommand{\thesection}{Appendix~\Alph{section}}
\section{Relevance labeling prompt}
\label{app:prompt}
Both labelers (LFM2.5-2.6B and Gemma~4~E4B) receive the prompt below, with
the sentence inserted in place of \texttt{\{\}}. LFM2.5 decodes greedily while Gemma samples with temperature 1.0, top-p 0.95, top-k 64.

\begin{promptbox}{Relevance prompt}
\raggedright\small\sffamily
Classify whether the TARGET SENTENCE contains information about the target
place that could help characterize its land use, land cover, or geographic
environment from remote sensing, either directly or through observable proxies.

\smallskip
Return exactly one token: yes or no.

\smallskip
Answer yes for information about vegetation, agriculture, forests, water, soil
or surface, terrain, buildings, settlements, infrastructure, transport networks,
mining, managed land, or other human or natural features with a spatial or
remotely detectable signature.

\smallskip
Answer no for information only about history, administration, people, events,
demographics, economy, navigation, or activities with no meaningful land-use,
land-cover, or remotely detectable implication.

\smallskip
Output only the lowercase token yes or no.

\smallskip
TARGET SENTENCE: \texttt{\{\}}
\end{promptbox}

\clearpage
\section{Translation benchmark}
\label{app:translation}

\begin{figure}[h!]
  \centering
  \includegraphics[width=\linewidth]{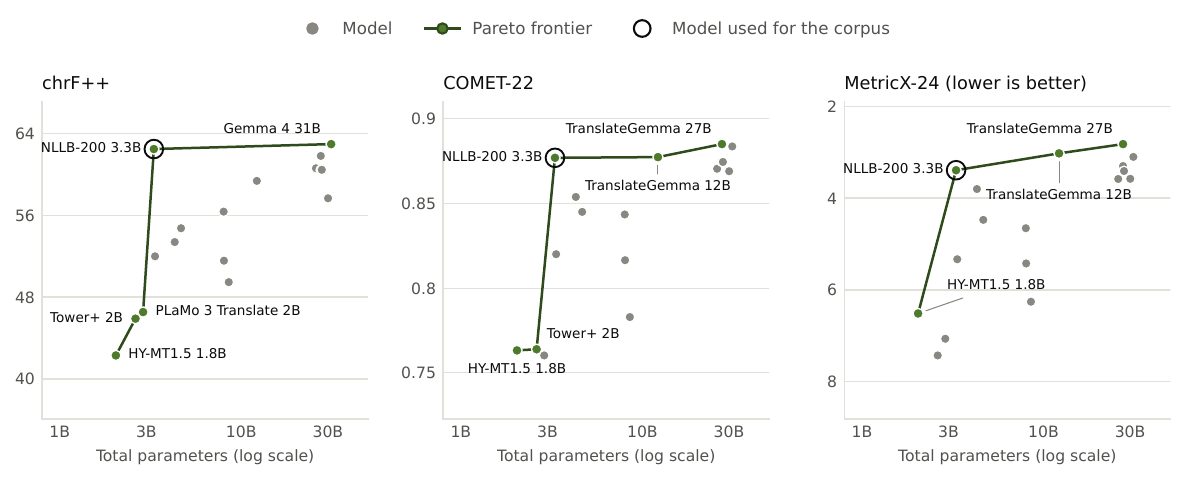}
  \caption{Translation quality into English against model size for the 17 benchmarked models, on the same 730,445 segments in 86 languages. Each panel shows one metric, with better upward. MetricX-24 is an error and therefore its axis is reversed. Green points and lines form the Pareto frontier. NLLB-200 3.3B is the model used for the corpus (shown with the ring).}
  \label{fig:translation-pareto}
\end{figure}

All 17 models are assessed on five public test sets from a given language to English: FLORES+ devtest~\citep{flores101,nllb} and NTREX-128~\citep{ntrex}  which are originally in English and translated in other languages, WMT22 and WMT23~\citep{wmt22,wmt23} which are originally written in their source language as well as Tatoeba~\citep{tatoeba} which are short sentences written by volunteers. The total number of segments tested is 730,445. We stick to greedy decoding and allow the models to generate as much as three times the source language tokens. We keep inference of LLMs on vLLM in bfloat16 using their own translation prompt and turning thinking off. NLLB-200 3.3B which is kept as the translator for the corpus is used through CTranslate2 in float16. We score each translation against its human reference using chrF++~\citep{chrfpp}, COMET-22~\citep{comet22} and MetricX-24~\citep{metricx24}. The neural metrics only cover 78 of the 87 languages and NLLB does not support West Frisian which we skip. Figure~\ref{fig:translation-pareto} places each assessed model against its size. This allows us to choose the smallest model capable enough to perform the translation task at scale. Translations, scores and code are public at~\citep{pampa_corpus,pampa_code}.

\clearpage
\section{Captioning prompt}
\label{app:caption-prompt}
Both captioners (Gemma~4~E4B and LFM3-VL-2B) receive the prompt below with each photo. Each photo takes 280 visual tokens and each caption at most 1,024 new tokens.
Gemma samples with temperature 1.0, top-p 0.95, top-k 64 and a seed derived from the photo.
LFM samples with temperature 0.1, top-k 50 and repetition penalty 1.1, with thinking off.
Both follow the defaults of their model card.
The 311 LFM captions cut at 1,024 tokens were generated again with 2,048, and 18 of them with 4,096.

\begin{promptbox}{Captioning prompt}
\raggedright\footnotesize\sffamily
You are analyzing representative ground-level photography from a global land-survey campaign; the sample point may be anywhere on Earth (tropical, arid, temperate, boreal, alpine, wetland, or coastal). The camera stands at a sample point and looks outward; the land cover AT THE FOREGROUND/CENTER is the DOMINANT cover that must be characterized. Background elements (distant trees, buildings, hills) are CONTEXT only and must never override the dominant foreground cover.\\
Look carefully at the scene for the following components, then write what you see as one detailed, cohesive paragraph of plain prose. The components are a checklist for your observation only: do not name them, number them, or write any field label in the paragraph, and do not use bullets, headings or lists:

\smallskip
1. image\_medium: State clearly whether the scene depicts real-world photography, a painting/artwork, a map, an abstract drawing/illustration, a text graphic, or a close-up indoor sign/object.\\
2. dominant\_cover: The single land-cover type occupying most of the foreground/center (e.g. cereal crop, grassland, bare soil, broadleaved trees, built surface, sand, snow/ice, water, wetland).\\
3. cover\_fraction\_estimate: Share of the visible ground area that is vegetation vs bare soil/rock vs sealed/built surface vs water/ice.\\
4. visible\_evidence \& salient\_objects: Primary foreground objects, structures, architectural elements, vehicles, or natural formations visible. Describe them naturally as a human observer would.\\
5. vegetation\_detail: Height, leaf/frond shape, seed-head/flower form, rows or not (cereals, broadleaf/industrial crops, grassland, woody cover broadleaved vs coniferous vs palm).\\
6. vegetation\_condition \& phenological\_stage: Vigor (vigorous-green, senescent, dead/brown) and growth stage (emerging, full-canopy, harvested/stubble).\\
7. canopy\_structure: Canopy closure (closed, open, scattered) and height (low shrub \textless{}2m, small trees 2-5m, mature trees \textgreater{}5m).\\
8. soil\_surface\_state \& lithology: Exposed ground sealing (permeable, unsealed, sealed-impervious) and visibly exposed soil/rock texture and color.\\
9. structure\_and\_pattern: Terrain slope, parcel boundaries, linear features (crop rows, tramlines, ditches, tracks), or recent disturbances.\\
10. context\_background: Elements visible in the distance or periphery (buildings, treelines, mountains, water bodies) that are not the sample point cover.\\
11. human\_evidence \& activities: Visible signs of human use (buildings, machinery, fences, planted rows, paths, irrigation, or a selfie where a person is visiting a landmark or hiking).

\smallskip
IMPORTANT CONSTRAINTS:

\smallskip
* Do not assign a LULC category code or label. Focus purely on describing what is visually supported.\\
* Describe the physical landscape, environment, and scene directly.\\
* Synthesize what is seen into a single, seamless narrative describing the depicted real-world environment.\\
* Write one paragraph of continuous sentences. Start directly with the description: no preface, no title, and no field name such as ``image\_medium:'' or ``dominant\_cover:'' before or inside the paragraph.
\end{promptbox}

\clearpage
\section{Assessment prompt}
\label{app:assessment-prompt}
\texttt{Qwen3.5-9B} receives a system message and a user message for each text, and decodes greedily with a repetition penalty of 1.1, the thinking mode off and at most 4,096 new tokens. Corpus sentences and photo captions get the same prompt, with the text inserted in place of \texttt{\{text\}}. The EUNIS and WorldCover prompts differ only in the words shown in brackets below and in the class list. The answer's last line, starting with \texttt{FINAL:}, is parsed into class identifiers.

\begin{promptbox}{System message}
\raggedright\small\sffamily
You read one sentence about a place and name the [EUNIS habitat classes | ESA WorldCover land-cover classes] of the area around that place. The sentence may be about a building, a business or an event: use any clue about the location (town or countryside, coast, mountains, forest, water, farmland) to infer the surrounding [habitats | land cover]. Most places have one to three classes. Name every class that is likely, even if the sentence does not state it. Use only identifiers from the list. Think briefly, in a few sentences, then end with one line: \texttt{FINAL: \textless{}identifiers separated by commas\textgreater{}}. Answer \texttt{FINAL: none} only if the sentence gives no clue at all about the place.
\end{promptbox}

\begin{promptbox}{User message (WorldCover)}
\raggedright\small\sffamily
Land-cover classes: \\
- TREE\_COVER: Tree cover \\
- SHRUBLAND: Shrubland \\
- GRASSLAND: Grassland \\
- CROPLAND: Cropland \\
- BUILT\_UP: Built-up \\
- BARE\_SPARSE: Bare or sparse vegetation \\
- SNOW\_ICE: Snow and ice \\
- PERMANENT\_WATER: Permanent water bodies \\
- HERBACEOUS\_WETLAND: Herbaceous wetland \\
- MANGROVES: Mangroves \\
- MOSS\_LICHEN: Moss and lichen

\smallskip
Sentence: \\
\texttt{\{text\}}
\end{promptbox}

For EUNIS, the list is headed ``Habitat classes'' and holds the 280 finest classes of the map, each with its path in the EUNIS hierarchy. The map's \texttt{NODATA} class is left out, and the five classes without a name in the map legend (urban, sea and inland waters) get the short description shown. We show an excerpt below.

\begin{promptbox}{User message (EUNIS, excerpt)}
\raggedright\small\sffamily
Habitat classes: \\
- URBAN: Built-up areas: towns, villages, industry, roads \\
- SEA: Sea and marine waters \\
- WATER\_COURSES: Rivers, streams and canals \\
- LAKES\_RESERVOIRS: Lakes, ponds and reservoirs \\
- TRANSITIONAL\_WATERS: Estuaries and coastal lagoons \\
- MA211: Littoral biogenic habitats \textgreater{} Arctic littoral biogenic habitats \textgreater{} Arctic coastal saltmarsh \\
- MA221: Littoral biogenic habitats \textgreater{} Atlantic littoral biogenic habitats \textgreater{} Atlantic saltmarsh driftline \\
- MA222: Littoral biogenic habitats \textgreater{} Atlantic littoral biogenic habitats \textgreater{} Atlantic upper saltmarsh \\
\dots{} \\
- V65: Vegetated man-made habitats \textgreater{} Tree dominated man-made habitats \textgreater{} Small evergreen broadleaved planted other wooded land \\
- V66: Vegetated man-made habitats \textgreater{} Tree dominated man-made habitats \textgreater{} Small coniferous planted other wooded land

\smallskip
Sentence: \\
\texttt{\{text\}}
\end{promptbox}

\end{document}